\documentclass{article}
\usepackage{spconf,amsmath,graphicx,booktabs}
\usepackage[hidelinks]{hyperref}

\title{Multiple frozen encoders with language nuisance projection and supervised contrastive alignment for cross-lingual face-voice association}

\name{
\begin{tabular}{c}
Mubashra Fayyaz$^{1}$\, Rauf Ahmed Shams Malick$^{2}$
\end{tabular}}
\address{
\begin{tabular}{c}
$^{1}$National University of Computer and Emerging Sciences, Karachi, Pakistan\\
$^{2}$Al-Ghazali University, Karachi, Pakistan
\end{tabular}}

\begin{document}
\ninept
\maketitle

\begin{abstract}
This paper describes the FAST-Fair submission to the FLAG 2027 face-voice association challenge. All pretrained encoders are kept frozen. Faces are represented by CLIP ViT-L/14 embeddings and voices by the concatenated embeddings of six pretrained speech models, from which a nuisance attribute projection removes eight directions related to language. A head with separate face and voice branches is trained with an identity classification loss, an orthogonal projection loss and a supervised contrastive loss between face and voice embeddings. Training uses the challenge data, MAV-Celeb v1 to v3 and up to 2,352 VoxCeleb2 identities, with clips detected as Bengali removed. The best evaluation submission, the equally weighted average of two systems, obtains a mean EER of 23.43\%. Code and trained models are available at \url{https://github.com/mubashrafayyaz-cs/flag2027}.
\end{abstract}

\section{Introduction}
\label{sec:intro}
The Face-voice Association across LAnguages and Gender (FLAG) 2027 Challenge \cite{flag27} poses face-voice association as a verification task: given a face image and a speech segment, a system must decide whether both belong to the same person. Test speech is in English, which is present in the training data, and in Bengali, which is not. Each language is evaluated with random impostors and with same-gender impostors, and the final metric is the mean equal error rate (EER) over these four conditions. Earlier work learned a shared latent space for the cross-modal mapping of audio and visual signals \cite{nawaz19} and trained a single branch on both modalities \cite{sbnet}. The FAME 2024 and FAME 2026 challenges studied how language affects face-voice association \cite{fame24, fame26}. Systems in this series built on the FOP baseline \cite{fop} aligned face and voice embeddings before fusion \cite{paeff}, revised the fusion module \cite{rfop}, used multimodal foundation models \cite{farhadipour}, or learned a shared embedding space with an angular margin loss and age and gender features \cite{simic}. Related work places identity centres on a regular simplex \cite{ma25} or fixes class prototypes with maximum separation \cite{moscati26}. The FAST-Fair system keeps all pretrained encoders frozen and trains a head based on FOP with an additional supervised contrastive alignment loss.

\section{Methodology}
\label{sec:method}
\begin{figure*}[t]
\centering
\includegraphics[width=\textwidth]{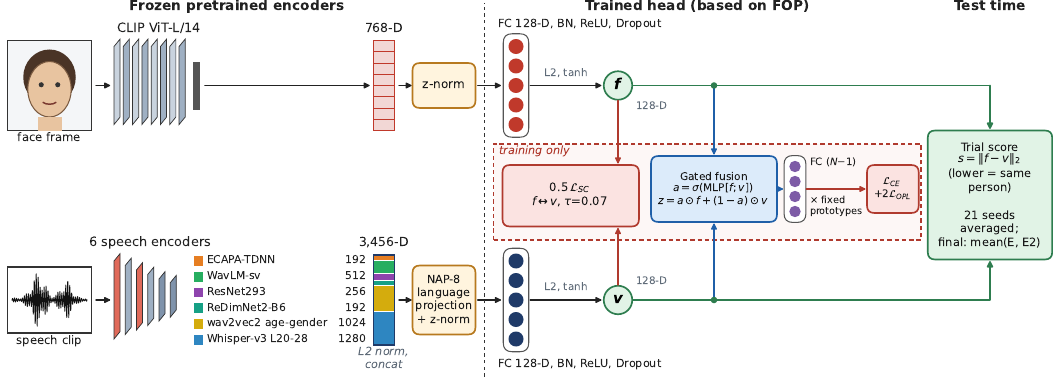}
\caption{Architecture of the FAST-Fair system. Frozen encoders produce a face vector of 768 dimensions and a voice vector of 3,456 dimensions. Two trained branches map them to embeddings of 128 dimensions, $f$ and $v$. The gated fusion module, the prototype classifier and the losses in the dashed band are used only during training; at test time a trial is scored by the L2 distance between $f$ and $v$.}
\label{fig:system}
\end{figure*}

Fig.~\ref{fig:system} shows the complete system. The face branch receives the CLIP embedding and the voice branch receives the projected voice vector described in Section~\ref{sec:data}. Following FOP \cite{fop}, each branch consists of a fully connected layer with 128 units, batch normalisation, ReLU and dropout, followed by L2 normalisation and tanh, which give the embeddings $f$ and $v$. During training, a gate $a=\sigma(\mathrm{MLP}([f;v]))$ is computed from both embeddings and the fused embedding $z=a\odot f+(1-a)\odot v$ is passed to a linear layer that projects onto fixed prototypes with maximum class separation \cite{kasarla, moscati26}. The training objective is $\mathcal{L} = \mathcal{L}_{CE} + 2\,\mathcal{L}_{OPL} + 0.5\,\mathcal{L}_{SC}$. The cross-entropy and orthogonal projection losses are computed on $z$, and $\mathcal{L}_{SC}$ is the supervised contrastive loss \cite{supcon} in its $\mathcal{L}_{out}$ form ($\tau=0.07$), computed between the face and voice embeddings of a batch with all samples of an identity as positives. Each batch contains 64 identities with 8 clips each, with challenge identities oversampled. We use Adam with a learning rate of $10^{-4}$, weight decay 0.01 and a cosine schedule. Each system averages the scores of 21 heads trained with different seeds. A trial is scored by the L2 distance between its face and voice embeddings, with no score normalisation or calibration, and every trial is scored independently.

\textbf{Model selection.} Modifications were assessed by 5-fold cross-validation on the challenge identities, with disjoint identities across folds and with random and same-gender trial lists. An improvement was evaluated again on an independent set of folds and seeds and retained only if it reduced the mean EER by at least 0.4, or the same-gender EER by at least 0.5 without degrading the random condition. The progress leaderboard was used only to choose among completed systems.

\section{Data and features}
\label{sec:data}
\textbf{Training data.} In addition to the 70 challenge identities, we used MAV-Celeb v1, v2 and v3 \cite{mavceleb}, approved by the organizers, which contribute 204 identities speaking English, Urdu, Hindi and German. We further used VoxCeleb2 \cite{vox2}, with 1,236 identities in system~E and 1,116 more in system~E2 (1,510 and 2,626 identities in total). Clips classified as Bengali by the VoxLingua107 language identifier \cite{voxlingua} were discarded. One face frame is extracted per clip. Progress and evaluation data were used for inference only.

\textbf{Features.} Faces are represented by the CLIP ViT-L/14 image embedding \cite{clip} with 768 dimensions. Voices are represented by the concatenation, with 3,456 dimensions, of six L2 normalised embeddings from ECAPA-TDNN \cite{ecapa} (the organizers' extractor), WavLM-base-plus-sv \cite{wavlm}, WeSpeaker ResNet293 \cite{wespeaker}, ReDimNet2 \cite{redimnet}, a wav2vec2 age and gender model \cite{agegender}, and the Whisper-large-v3 encoder \cite{whisper} (layers 20 to 28, pooled over frames without padding).

\textbf{Language nuisance projection.} For each of the 204 MAV-Celeb speakers with recordings in two languages, the mean voice vector of the recordings in the other language is subtracted from that of the English recordings. The eight leading singular vectors of these differences are projected out of every voice vector during training and testing, following \cite{nap}. Each dataset is z-normalised with statistics from its own training portion; test inputs use the challenge training statistics.

\section{Results}
\label{sec:results}
\begin{table}[t]
\centering\footnotesize
\caption{EER (\%) on the progress and evaluation sets. rnd/sg: random/same-gender impostors; En/Bn: English/Bengali.}
\label{tab:results}
\setlength{\tabcolsep}{3pt}
\begin{tabular}{lccccc}
\toprule
System & rnd-En & rnd-Bn & sg-En & sg-Bn & mean\\
\midrule
\multicolumn{6}{l}{\emph{Baseline, progress set}}\\
FOP baseline \cite{fop} & 32.54 & 38.12 & 32.99 & 44.01 & 36.92\\
\midrule
\multicolumn{6}{l}{\emph{FAST-Fair, progress set}}\\
A, 5 voice models & 22.22 & 21.05 & 37.07 & 32.02 & 28.09\\
C = A + Whisper + NAP & 20.44 & 20.34 & 35.23 & 30.79 & 26.70\\
D = C + align ($\mathcal{L}_{in}$) & 16.87 & 16.07 & 31.57 & 26.29 & 22.70\\
E = C + align ($\mathcal{L}_{out}$) & 16.47 & 16.22 & 29.53 & 26.43 & 22.16\\
E2 = E + 1,116 ids & 16.07 & 15.36 & 29.12 & 27.11 & 21.92\\
J = E + LoRA CLIP & 17.26 & 15.79 & 29.74 & 25.89 & 22.17\\
\midrule
\multicolumn{6}{l}{\emph{FAST-Fair, evaluation set}}\\
E2 & 18.88 & 16.21 & 26.44 & 32.68 & 23.55\\
\textbf{avg(E, E2)} & 18.88 & 16.21 & 25.96 & 32.68 & \textbf{23.43}\\
\bottomrule
\end{tabular}
\end{table}

In Table~\ref{tab:results}, the contrastive alignment loss produced the largest single improvement, reducing the mean EER on the progress set from 26.70\% (C) to 22.70\% (D) with gains in all four conditions, and the $\mathcal{L}_{out}$ formulation lowered the same-gender English EER by a further 2.0 points. All evaluation systems were fixed before the evaluation data were released, and their mean EERs lie within 0.22 points of one another. Relative to the progress set, the same-gender Bengali EER of E2 increased by 5.6 points, whereas the other conditions changed by less than 3 points. The best submission ranked 31st of 45 on the provisional evaluation leaderboard.

\section{Negative results}
\label{sec:negative}
The following variants were evaluated with the protocol of Section~\ref{sec:method} and were not retained.
\begin{itemize}
\setlength{\itemsep}{0pt}
\item \textbf{Additional VoxCeleb2 identities.} Gains ended at approximately 2,600 identities. Each additional part raised the same-gender Bengali EER (26.43, 27.11 and 28.20\%).
\item \textbf{Encoder fine-tuning without Bengali data.} Cross-modal fine-tuning of ECAPA reduced its standalone EER from 13.05\% to 11.10\% but gave no gain within the voice stack, and LoRA adaptation of CLIP (system J) did not improve on system E.
\item \textbf{Other encoders and features}: seven alternative face encoders, among them ArcFace, SigLIP~2 and DINOv3 (encoders with stronger face identification gave worse association, and replacing CLIP added 1.1 to 2.8 points), further speaker encoders, intermediate layers, prosodic features, and pretrained cross-modal models (31.6 to 37.6\% EER zero-shot).
\item \textbf{Training with gender and age information} (losses within each gender, separate heads per gender, same-gender margins, consistency terms) and \textbf{other objectives} (SigLIP, SDM, proxy-anchor and AUC losses, cosine scoring, NAP with 24 directions).
\item \textbf{Hyperparameter optimisation} improved the cross-validation EER by 1.09 points but increased the EER on the progress set by 0.43 points.
\end{itemize}

\section{Conclusion}
\label{sec:conclusion}
The FAST-Fair system keeps all pretrained encoders frozen and trains only a head based on FOP. The largest gain came from a supervised contrastive loss between face and voice embeddings, which reduced the mean EER on the progress set by 4.0 points, and the final submission obtained a mean evaluation EER of 23.43\%. Same-gender trials in Bengali remained the most difficult condition and are left for future work. AI tools were used to assist with code development and editing.

\bibliographystyle{IEEEbib}

\begin{thebibliography}{99}\small
\setlength{\itemsep}{0pt}
\bibitem{flag27} M.~Moscati, S.~Khandoker, M.~S.~Saeed, S.~Nawaz, F.~Noor, R.~K.~Das, M.~Noman, J.~Mir, M.~H.~Yousaf, K.~Malik, and M.~Schedl, ``Face-voice association across languages and gender (FLAG) 2027 challenge evaluation plan,'' \emph{arXiv preprint arXiv:2609.17913}, 2026.
\bibitem{nawaz19} S.~Nawaz, M.~K.~Janjua, I.~Gallo, A.~Mahmood, and A.~Calefati, ``Deep latent space learning for cross-modal mapping of audio and visual signals,'' in \emph{Proc. Digital Image Computing: Techniques and Applications (DICTA)}, 2019, pp.~1--7.
\bibitem{sbnet} M.~S.~Saeed, S.~Nawaz, M.~H.~Khan, M.~Z.~Zaheer, K.~Nandakumar, M.~H.~Yousaf, and A.~Mahmood, ``Single-branch network for multimodal training,'' in \emph{Proc. ICASSP}, 2023, pp.~1--5.
\bibitem{fame24} M.~S.~Saeed, S.~Nawaz, M.~Moscati, R.~K.~Das, M.~S.~Tahir, M.~Z.~Zaheer, M.~I.~Liaqat, M.~H.~Khan, K.~Nandakumar, M.~H.~Yousaf, and M.~Schedl, ``A synopsis of FAME 2024 challenge: Associating faces with voices in multilingual environments,'' in \emph{Proc. 32nd ACM International Conference on Multimedia}, 2024, pp.~11333--11334.
\bibitem{fame26} M.~Moscati, A.~Abdullah, M.~S.~Saeed, S.~Nawaz, R.~K.~Das, M.~Z.~Zaheer, J.~Mir, M.~H.~Yousaf, K.~M.~Malik, and M.~Schedl, ``Linking faces and voices across languages: Insights from the FAME 2026 challenge,'' in \emph{Proc. ICASSP}, 2026, pp.~21793--21795.
\bibitem{fop} M.~S.~Saeed, M.~H.~Khan, S.~Nawaz, M.~H.~Yousaf, and A.~Del~Bue, ``Fusion and orthogonal projection for improved face-voice association,'' in \emph{Proc. ICASSP}, 2022.
\bibitem{paeff} A.~Hannan, M.~A.~Manzoor, S.~Nawaz, M.~I.~Liaqat, M.~Schedl, and M.~Noman, ``PAEFF: Precise alignment and enhanced gated feature fusion for face-voice association,'' in \emph{Proc. Interspeech}, 2025.
\bibitem{rfop} A.~Hannan, F.~Malik, H.~Jabbar, S.~S.~Sadiq, and M.~Noman, ``RFOP: Rethinking fusion and orthogonal projection for face-voice association,'' in \emph{Proc. ICASSP}, 2026.
\bibitem{farhadipour} A.~Farhadipour, T.~Vukovic, and V.~Dellwo, ``Towards language-independent face-voice association with multimodal foundation models,'' in \emph{Proc. ICASSP}, 2026.
\bibitem{simic} C.~Simic, K.~Riedhammer, and T.~Bocklet, ``Shared multi-modal embedding space for face-voice association,'' in \emph{Proc. ICASSP}, 2026.
\bibitem{ma25} Q.~Ma, F.~Bu, R.~Wang, L.~Bu, Y.~Wang, and Z.~Li, ``Cross-modal simplex center learning for speech-face association,'' \emph{Computers, Materials \& Continua}, vol.~82, no.~3, pp.~5169--5184, 2025.
\bibitem{moscati26} M.~Moscati, O.~Kats, M.~Noman, M.~Z.~Zaheer, Y.~Hou, M.~Schedl, and S.~Nawaz, ``Face-voice association with inductive bias for maximum class separation,'' in \emph{Proc. ICASSP}, 2026.
\bibitem{kasarla} T.~Kasarla, G.~J.~Burghouts, M.~van~Spengler, E.~van~der~Pol, R.~Cucchiara, and P.~Mettes, ``Maximum class separation as inductive bias in one matrix,'' in \emph{Proc. NeurIPS}, 2022.
\bibitem{supcon} P.~Khosla, P.~Teterwak, C.~Wang, A.~Sarna, Y.~Tian, P.~Isola, A.~Maschinot, C.~Liu, and D.~Krishnan, ``Supervised contrastive learning,'' in \emph{Proc. NeurIPS}, 2020.
\bibitem{mavceleb} S.~Nawaz, M.~S.~Saeed, P.~Morerio, A.~Mahmood, I.~Gallo, M.~H.~Yousaf, and A.~Del~Bue, ``Cross-modal speaker verification and recognition: A multilingual perspective,'' in \emph{Proc. CVPR Workshops}, 2021, pp.~1682--1691.
\bibitem{vox2} J.~S.~Chung, A.~Nagrani, and A.~Zisserman, ``VoxCeleb2: Deep speaker recognition,'' in \emph{Proc. Interspeech}, 2018.
\bibitem{voxlingua} J.~Valk and T.~Alum\"ae, ``VoxLingua107: A dataset for spoken language recognition,'' in \emph{Proc. SLT}, 2021.
\bibitem{clip} A.~Radford, J.~W.~Kim, C.~Hallacy, A.~Ramesh, G.~Goh, S.~Agarwal, G.~Sastry, A.~Askell, P.~Mishkin, J.~Clark, G.~Krueger, and I.~Sutskever, ``Learning transferable visual models from natural language supervision,'' in \emph{Proc. ICML}, 2021.
\bibitem{ecapa} B.~Desplanques, J.~Thienpondt, and K.~Demuynck, ``ECAPA-TDNN: Emphasized channel attention, propagation and aggregation in TDNN based speaker verification,'' in \emph{Proc. Interspeech}, 2020.
\bibitem{wavlm} S.~Chen, C.~Wang, Z.~Chen, Y.~Wu, S.~Liu, Z.~Chen, J.~Li, N.~Kanda, T.~Yoshioka, X.~Xiao, J.~Wu, L.~Zhou, S.~Ren, Y.~Qian, Y.~Qian, J.~Wu, M.~Zeng, X.~Yu, and F.~Wei, ``WavLM: Large-scale self-supervised pre-training for full stack speech processing,'' \emph{IEEE Journal of Selected Topics in Signal Processing}, vol.~16, no.~6, pp.~1505--1518, 2022.
\bibitem{wespeaker} H.~Wang, C.~Liang, S.~Wang, Z.~Chen, B.~Zhang, X.~Xiang, Y.~Deng, and Y.~Qian, ``WeSpeaker: A research and production oriented speaker embedding learning toolkit,'' in \emph{Proc. ICASSP}, 2023.
\bibitem{redimnet} I.~Yakovlev, R.~Makarov, A.~Balykin, P.~Malov, A.~Okhotnikov, and N.~Torgashov, ``Reshape dimensions network for speaker recognition,'' in \emph{Proc. Interspeech}, 2024, pp.~3235--3239.
\bibitem{agegender} F.~Burkhardt, J.~Wagner, H.~Wierstorf, F.~Eyben, and B.~Schuller, ``Speech-based age and gender prediction with transformers,'' in \emph{Proc. 15th ITG Conference on Speech Communication}, 2023.
\bibitem{whisper} A.~Radford, J.~W.~Kim, T.~Xu, G.~Brockman, C.~McLeavey, and I.~Sutskever, ``Robust speech recognition via large-scale weak supervision,'' in \emph{Proc. ICML}, 2023.
\bibitem{nap} A.~Solomonoff, W.~M.~Campbell, and I.~Boardman, ``Advances in channel compensation for SVM speaker recognition,'' in \emph{Proc. ICASSP}, 2005.
\end{thebibliography}

\end{document}